\documentclass[10pt,conference]{IEEEtran}
\IEEEoverridecommandlockouts

\usepackage{cite}
\usepackage{amsmath,amssymb,amsfonts}
\usepackage{algorithmic}
\usepackage{graphicx}
\usepackage{textcomp}
\usepackage{xcolor}
\def\BibTeX{{\rm B\kern-.05em{\sc i\kern-.025em b}\kern-.08em
    T\kern-.1667em\lower.7ex\hbox{E}\kern-.125emX}}
\usepackage{placeins}
\usepackage{flafter} %
\usepackage{booktabs}
\usepackage{array}
\usepackage{multirow}
\usepackage{url}

\usepackage{tikz}
\usetikzlibrary{positioning,arrows.meta,fit,backgrounds,shapes.geometric}

\newcommand{\sys}{WaOps}

\makeatletter
\newcommand{\linebreakand}{%
  \end{@IEEEauthorhalign}
  \hfill\mbox{}\par
  \mbox{}\hfill\begin{@IEEEauthorhalign}
}
\makeatother

\newcommand{\answerbox}[1]{\par\smallskip\noindent\setlength{\fboxsep}{3pt}\fcolorbox{black!45}{black!5}{\parbox{\dimexpr\columnwidth-2\fboxsep-2\fboxrule\relax}{#1}}\par\smallskip}
\begin{document}

\title{Beyond Coding Agents: Deploying LLM Agents\\ for Production Operations at WhatsApp}

\author{\IEEEauthorblockN{Aravindan Ilango}
\IEEEauthorblockA{\textit{Meta}\\
Menlo Park, USA \\
aravindanilango@meta.com}
\and
\IEEEauthorblockN{Miriam Pena}
\IEEEauthorblockA{\textit{Meta}\\
Menlo Park, USA \\
miriampena@meta.com}
\and
\IEEEauthorblockN{Iurii Chuiko}
\IEEEauthorblockA{\textit{Meta}\\
Seattle, USA \\
chuyko@meta.com}
\and
\IEEEauthorblockN{Hanlong Zheng}
\IEEEauthorblockA{\textit{Meta}\\
Menlo Park, USA \\
hanlongzheng@meta.com}
\linebreakand
\IEEEauthorblockN{Mike McCall}
\IEEEauthorblockA{\textit{Meta}\\
Cambridge, USA \\
mcmccall@meta.com}
\and
\IEEEauthorblockN{Aparup Banerjee}
\IEEEauthorblockA{\textit{Meta}\\
Menlo Park, USA \\
abanerjee@meta.com}
\and
\IEEEauthorblockN{Syamla Bandla}
\IEEEauthorblockA{\textit{Meta}\\
Menlo Park, USA \\
syamla@meta.com}
}

\maketitle

\begin{abstract}
Operating large-scale online services is costly and knowledge-intensive: failures cascade along service dependencies and across regions, often surfacing far from their cause, and diagnosing them requires correlating metrics and logs, as well as continuous code and configuration changes, across fragmented tools. Large language model (LLM) agents that interleave reasoning with tool calls are well suited to this iterative, evidence-driven diagnosis. Yet, although coding agents are widely adopted and studied, operations agents remain harder to deploy, because they act on live production systems and lack readily available ground truth.

This paper presents \sys{}, an LLM-based system for investigations and operations, deployed at WhatsApp, which serves more than three billion people through more than a hundred distributed services. \sys{} automatically investigates infrastructure alerts as they fire, handling thousands each month, and assists engineers with routine operational tasks. It maintains operational knowledge as version-controlled skills that execute unchanged across agent harnesses, enforces safeguards at the platform level through a dedicated agent identity, an audited execution environment, and human approval of high-risk changes, and converts recurring failures and engineer feedback into reviewed improvements.

In observational studies across WhatsApp's infrastructure, \sys{} produced an initial alert analysis within a median of approximately five minutes, and engineers consulted it on a third of the alerts they opened. Measured against independently built ground truths, it identified the exact root cause for 41\% of alerts, or 65\% including directionally correct diagnoses, and misled on only 4\%, outperforming a general-purpose agent. Alerts on which engineers consulted it cleared 32\% sooner at the median. We discuss the limitations of these measurements and distill lessons on portable operational knowledge, proactive investigation, platform-enforced safeguards, and self-improvement from recurring failures.
\end{abstract}


\section{Introduction}
\label{sec:intro}

Keeping a large-scale online service reliable demands sustained engineering effort and specialized knowledge. WhatsApp serves more than three billion monthly active users~\cite{meta2025q1} and was reported to deliver roughly 100 billion messages a day~\cite{techcrunch2020whatsapp}. At this scale, even brief degradation disrupts communication for people and businesses worldwide. It runs as more than a hundred distributed services, most written in Erlang, deployed across data-center regions in North America and Europe. These services share storage systems, such as an internal Erlang key-value store built on Raft~\cite{ongaro2014raft} and RocksDB~\cite{dong2021rocksdb}. Each service runs on many \emph{nodes}, Erlang runtime instances spread across hosts in several regions. Engineers are organized into \emph{on-call rotations}: an engineer from the owning team, typically for a week at a time, responds to the team's alerts from the monitoring platform and to incidents. Beyond alerts, engineers also provision capacity, run disaster-recovery drills, and dig through logs to reduce recurring errors that never trigger an alert. We use WhatsApp as a running example, but these operational characteristics are common to large distributed systems, and we describe its systems by their generic roles.

Diagnosing what went wrong is the most knowledge-intensive part of responding to an alert or incident~\cite{chen2019incident,ghosh2022fight}. An engineer reads the detector that raised the alert, its sometimes outdated runbook, breaks the metric down by region and node, queries metrics, event logs, and service logs, checks recent changes, and looks for related incidents before forming a hypothesis. We estimate that \emph{orientation}, understanding an alert and its context, alone takes 10--15 minutes, and a full investigation from 15 minutes to several hours, even for experienced engineers. Several properties of large systems make this work hard:

\begin{itemize}
  \item \textbf{Cross-service causality.} A symptom can originate in any service or dependency, so diagnosis follows it across service boundaries, owners, and tools; a latency alert may stem from a storage backend the service calls.
  \item \textbf{Evidence volume.} Much diagnostic evidence sits in large, unstructured per-node logs and crash dumps; finding the few relevant lines is itself a search problem.
  \item \textbf{Geographic distribution.} An anomaly must first be localized: an alert in one region while others are healthy points to a regional dependency or rollout.
  \item \textbf{Continuous change.} Code, configuration, canaries (trial deployments to a small subset of nodes before a full rollout), and experiments ship continuously, so every change in the incident window is a candidate cause.
  \item \textbf{Concurrent operations.} Migrations, disaster-recovery drills, and platform rollouts such as a new Erlang/OTP release run alongside production traffic; a team mid-migration may see an apparently unrelated alert and must decide whether to pause.
  \item \textbf{Tacit expertise.} Know-how such as ``a CPU spike on a single node is usually a load test or a canary'' is unevenly distributed, and the cost falls on on-call engineers, often outside working hours.
\end{itemize}

Large language model (LLM) agents that interleave reasoning with tool calls~\cite{yao2023react} are well suited to this iterative process, and prior work has shown promise for LLM-based root cause analysis (RCA) of cloud incidents~\cite{ahmed2023recommending,chen2024rcacopilot,wang2024rcagent,roy2024exploring,zhang2024automated}. Coding agents built on the same idea have been widely adopted in software development, but operations agents are harder to deploy: they act on live production systems rather than a sandboxed repository, they require access to operational evidence across service boundaries, and ground truth for whether a diagnosis is correct is hard to establish. The deployment gap concerns how to sustain agent-assisted operations in production: (i) maintaining operational knowledge across changing models and harnesses, the runtimes that drive a model's tool-use loop; (ii) integrating investigations into on-call workflows; (iii) enforcing operational-access and production-change controls; (iv) improving the system from production feedback; and (v) evaluating correctness and operational usefulness when ground truth is scarce.

This paper is an experience report on \sys{}, which went from a hackathon prototype to production infrastructure used by most of WhatsApp's infrastructure organization. We make the following contributions:

\begin{itemize}
  \item \textbf{A deployed architecture} (\S\ref{sec:design}) that keeps operational knowledge in version-controlled skills that run unchanged across harnesses, investigates paging alerts as they fire while also supporting interactive operations, enforces operational-access and production-change controls in the platform, and turns engineer feedback and recurring failures into reviewed skill changes, addressing (i)--(iv).
  \item \textbf{A production evaluation} (\S\ref{sec:eval}) of scale and latency, adoption and engagement, investigation quality, and resolution time, including a benchmark with independently constructed ground truths, blinded cross-model judging, and bias checks, addressing (v).
  \item \textbf{Lessons} (\S\ref{sec:lessons}) for practitioners building agents for operations, grounded in deployment experience and the production evaluation, on portable operational knowledge, proactive investigation, platform-enforced safeguards, and self-improvement from recurring failures.
\end{itemize}

\section{Operational Context}
\label{sec:context}

\textbf{Alerts and rotations.} A detector, defined in a configuration system and evaluated by the monitoring platform, specifies thresholds on a metric; an alert is the event raised when the data cross a detector's thresholds, and it clears once they return within bounds. Each detector specifies an urgency level, an owning on-call rotation, and optional runbook documentation (description, recovery steps, dashboards). Alerts at the two highest urgency levels typically page the on-call; we call these paging alerts.

\textbf{Operational load.} Each service is run by its owning on-call rotation, and the load is substantial: in a 30-day window, the alerts \sys{} handled were raised by 5,264 detectors owned by 42 on-call rotations and fired more than 10,000 times.

\textbf{Operational data access.} A typical investigation touches time-series metrics, event logs, per-node service logs and crash dumps, the deployment system, the change timeline (code changes, configuration pushes, canaries, experiments, disaster-recovery drills), capacity systems, distributed traces, and incident records. Metrics reside in a time-series store, and event logs in an in-memory database for real-time analysis. Most sources are reachable through a company-wide CLI, and service state through a service-specific operations CLI.

\textbf{Data Access at Scale.} Diagnosis depends on operational data that may cross service boundaries or reside in event-log tables owned by different teams and containing a variety of unstructured information. Providing broad operational-log access under platform-enforced controls within a single agentic session requires a specialized, audited execution environment, which we refer to as ``governed mode''. When the development of \sys{} began, no such environment existed for agentic operational debugging. Moreover, even localized, structured data that does not require governed mode may be safe to read but dangerous to act on. These constraints shaped much of the design (\S\ref{sec:design-privacy}).

\textbf{The agent ecosystem.} During the period we report on, the available agent harnesses changed repeatedly. The ecosystem includes interactive coding harnesses on developer machines and the Internal Agent Platform, which hosts headless runs launched by services through an API. The platform executes these runs on shared infrastructure with retries, progress tracking, persisted results, and support for governed mode, and runs different harnesses at several reasoning-effort levels. Any design that was coupled to one harness would have needed rewriting several times.

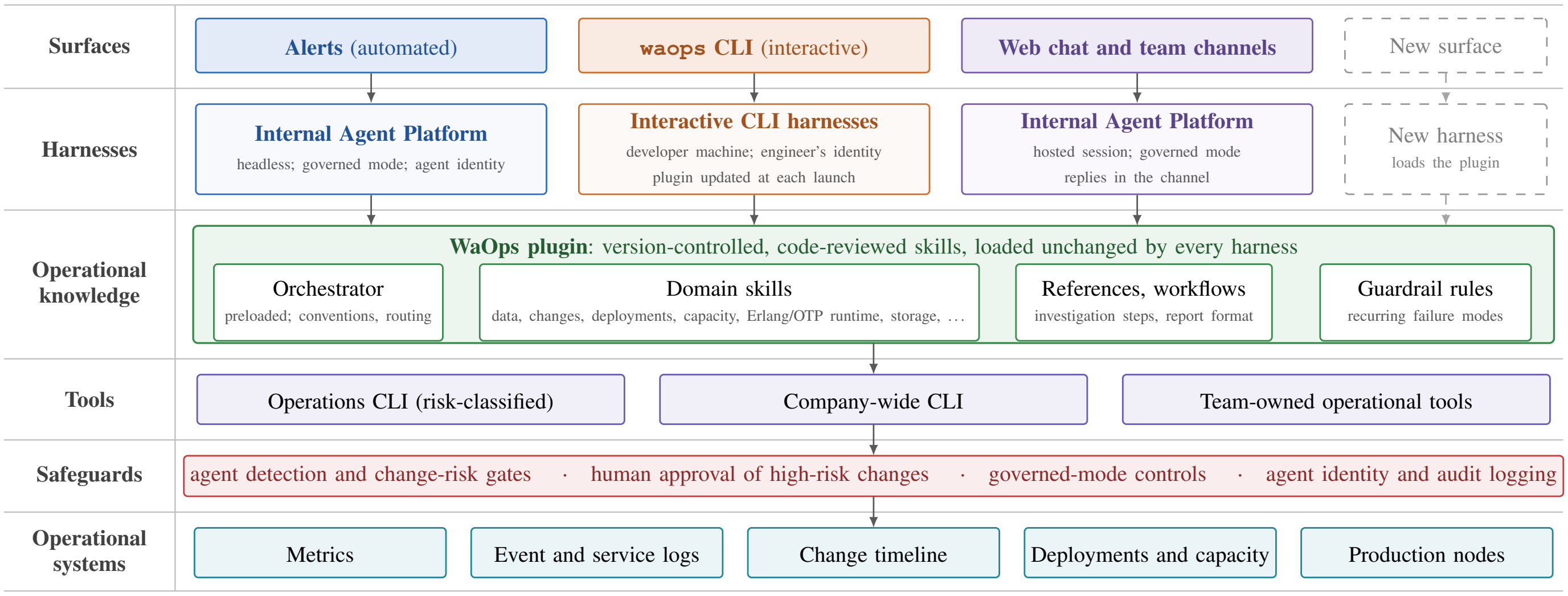
\begin{figure*}[t]
\centering
\resizebox{\textwidth}{!}{%
\begin{tikzpicture}[
  font=\scriptsize,
  base/.style={draw=black!70, line width=0.5pt, rounded corners=1.2pt, fill=white, align=center, inner sep=2pt},
  surf/.style={base, minimum height=6mm, text width=37.5mm, text height=1.7ex, text depth=0.45ex},
  harn/.style={base, minimum height=10mm, text width=37.5mm},
  newc/.style={draw=black!40, dashed, line width=0.5pt, rounded corners=1.2pt, text=black!50, align=center, inner sep=2pt},
  sub/.style={base, minimum height=5mm},
  one/.style={sub, text height=1.7ex, text depth=0.45ex},
  two/.style={sub, minimum height=8.5mm},
  lab/.style={font=\scriptsize\bfseries, text=black!75, align=center, text width=17mm},
  arr/.style={-{Latex[length=1.2mm, width=1mm]}, line width=0.5pt, black!65}]
  \definecolor{cauto}{RGB}{45,110,200}\definecolor{cint}{RGB}{215,110,40}\definecolor{cchat}{RGB}{120,90,180}
  \definecolor{csk}{RGB}{55,140,75}\definecolor{ctl}{RGB}{105,90,185}\definecolor{csg}{RGB}{200,60,60}\definecolor{csys}{RGB}{30,135,155}
  \foreach \y in {0.45,-0.475,-1.825,-3.475,-4.375,-5.175,-6.05}{ \draw[black!25, line width=0.4pt] (0.1,\y) -- (17.4,\y); }
  \draw[black!25, line width=0.4pt] (2.0,0.45) -- (2.0,-6.05);
  \node[lab] at (1.05,0)      {Surfaces};
  \node[lab] at (1.05,-1.15)  {Harnesses};
  \node[lab] at (1.05,-2.65)  {Operational\\knowledge};
  \node[lab] at (1.05,-3.925) {Tools};
  \node[lab] at (1.05,-4.775) {Safeguards};
  \node[lab] at (1.05,-5.625) {Operational\\systems};
  \node[surf, draw=cauto, fill=cauto!14] (s1) at (4.175,0)  {\textcolor{cauto!75!black}{\textbf{Alerts} (automated)}};
  \node[surf, draw=cint,  fill=cint!14]  (s2) at (8.425,0)  {\textcolor{cint!75!black}{\textbf{\texttt{waops} CLI} (interactive)}};
  \node[surf, draw=cchat, fill=cchat!12] (s3) at (12.675,0) {\textcolor{cchat!75!black}{\textbf{Web chat and team channels}}};
  \node[newc, minimum height=6mm, text width=21mm] (s4) at (16.1,0) {New surface};
  \node[harn, draw=cauto, fill=cauto!4] (h1) at (4.175,-1.15)  {\textcolor{cauto!75!black}{\textbf{Internal Agent Platform}}\\[1pt]{\tiny\color{black!65} headless; governed mode; agent identity}};
  \node[harn, draw=cint,  fill=cint!4]  (h2) at (8.425,-1.15)  {\textcolor{cint!75!black}{\textbf{Interactive CLI harnesses}}\\[1pt]{\tiny\color{black!65} developer machine; engineer's identity}\\{\tiny\color{black!65} plugin updated at each launch}};
  \node[harn, draw=cchat, fill=cchat!4] (h3) at (12.675,-1.15) {\textcolor{cchat!75!black}{\textbf{Internal Agent Platform}}\\[1pt]{\tiny\color{black!65} hosted session; governed mode}\\{\tiny\color{black!65} replies in the channel}};
  \node[newc, minimum height=10mm, text width=21mm] (h4) at (16.1,-1.15) {New harness\\{\tiny loads the plugin}};
  \foreach \i in {1,2,3}{ \draw[arr] (s\i) -- (h\i); \draw[arr] (h\i.south) -- (h\i.south |- 0,-2.0); }
  \draw[arr, black!35, dashed] (s4) -- (h4);
  \draw[arr, black!35, dashed] (h4.south) -- (h4.south |- 0,-2.0);
  \draw[draw=csk, fill=csk!9, line width=0.6pt, rounded corners=1.5pt] (2.2,-2.0) rectangle (17.3,-3.3);
  \node[font=\scriptsize, text=csk!65!black] at (9.75,-2.25) {\textbf{\sys{} plugin}: version-controlled, code-reviewed skills, loaded unchanged by every harness};
  \node[two, draw=csk, text width=24mm] (k1) at (3.7,-2.85)   {Orchestrator\\{\tiny\color{black!65} preloaded; conventions, routing}};
  \node[two, draw=csk, text width=54mm] (k2) at (8.15,-2.85)  {Domain skills\\{\tiny\color{black!65} data, changes, deployments, capacity, Erlang/OTP runtime, storage, \dots}};
  \node[two, draw=csk, text width=27mm] (k3) at (12.75,-2.85) {References, workflows\\{\tiny\color{black!65} investigation steps, report format}};
  \node[two, draw=csk, text width=22mm] (k4) at (15.875,-2.85) {Guardrail rules\\{\tiny\color{black!65} recurring failure modes}};
  \draw[arr] (9.75,-3.3) -- (9.75,-3.65);
  \node[one, draw=ctl, fill=ctl!9, minimum height=5.5mm, text width=46mm] (t1) at (4.615,-3.925) {Operations CLI (risk-classified)};
  \node[one, draw=ctl, fill=ctl!9, minimum height=5.5mm, text width=46mm] (t2) at (9.75,-3.925)  {Company-wide CLI};
  \node[one, draw=ctl, fill=ctl!9, minimum height=5.5mm, text width=46mm] (t3) at (14.885,-3.925) {Team-owned operational tools};
  \draw[arr] (9.75,-4.2) -- (9.75,-4.55);
  \node[base, draw=csg, fill=csg!9, text=csg!70!black, minimum height=4.5mm, minimum width=151mm] (sg) at (9.75,-4.775) {agent detection and change-risk gates \quad$\cdot$\quad human approval of high-risk changes \quad$\cdot$\quad governed-mode controls \quad$\cdot$\quad agent identity and audit logging};
  \draw[arr] (9.75,-5.0) -- (9.75,-5.35);
  \foreach \x/\t in {3.61/Metrics, 6.68/Event and service logs, 9.75/Change timeline, 12.82/Deployments and capacity, 15.89/Production nodes}{
    \node[one, draw=csys, fill=csys!9, minimum height=5.5mm, text width=26.5mm] at (\x,-5.625) {\t};
  }
\end{tikzpicture}}
\caption{\sys{} architecture. Each surface is served by a harness that drives a model: automated investigations run headless in governed mode under the agent identity, interactive sessions run on the engineer's machine, and chat requests run as hosted sessions on the Internal Agent Platform. Every harness loads the same \sys{} plugin, whose skills hold the operational knowledge and act through operational tools, whose calls pass platform-enforced safeguards before reaching operational systems. A new harness needs only to load the plugin.}
\label{fig:arch}
\end{figure*}

\section{Architecture}
\label{sec:design}

\subsection{Design Goals}

We set seven goals, each motivated by the context above:

\begin{itemize}
  \item \textbf{G1 Portability:} operational knowledge must outlive any particular harness or model.
  \item \textbf{G2 Tool parity:} the agent should use the same tools and data as an on-call engineer, under its own identity and audit controls.
  \item \textbf{G3 Proactivity:} the agent should begin investigating before the engineer does, rather than waiting for a request.
  \item \textbf{G4 Production safety:} the agent must not mutate production state without human review.
  \item \textbf{G5 Controlled operational access:} permissions and data restrictions for supported investigation paths should be enforced at the platform level.
  \item \textbf{G6 Verifiability:} every agent's claim must have a way to be verified by an auditor.
  \item \textbf{G7 Measurability:} every investigation and interaction must be instrumented.
\end{itemize}

\subsection{Skills: Operational Knowledge as Code}
\label{sec:design-skills}

Fig.~\ref{fig:arch} shows the \sys{} architecture. \sys{} packages operational knowledge as \emph{skills}, a format for giving agents task-specific context: instructions plus reference documents that an agent loads on demand~\cite{agentskills2026spec}. Skills are checked into the monorepo and reviewed like code; at the time of writing, they comprise 147 Markdown files and about 21K lines, and have received 548 commits from dozens of authors.

\textbf{Orchestrator.} A single orchestrator skill is preloaded in every session. It establishes WhatsApp and Erlang operational conventions, such as how services, nodes, and regions are named and how identifiers relate across tools, and it captures tacit operational expertise that is otherwise held only by senior engineers. It also states safety rules and a routing table to domain skills, defines the report format, and points to the investigation workflow.

\textbf{Domain skills.} Domain skills cover authorized operational diagnostics for service health, changes and deployments, capacity, disaster recovery, the Erlang/OTP runtime, and other specific infrastructure domains.  The agent sees only one-line skill descriptions and loads full skills as needed. Typically, the orchestrator loads appropriate skill based on the alert and skill description, and the skill routing table, however detector owners can instrument a detector to force-load a specific skill, which lets service teams onboard their alerts without modifying the orchestrator.

\textbf{Investigation workflow.} A reference workflow encodes how experienced on-call engineers approach an unfamiliar alert: scope the symptom first, breaking the metric down by region and instance; form two or three ranked hypotheses from a symptom-to-cause table; gather evidence for them in parallel; line the evidence up against the change timeline; and only then conclude. Many of its rules are guardrails added after observed agent failures (\S\ref{sec:lessons}, L5).

\textbf{Harness neutrality.} Skills must not depend on the harness or model that runs them: they reference only command-line tools and documents, and any harness-specific behavior lives in the harness integration rather than in the skill. The same skill directory therefore runs unchanged on the Internal Agent Platform and in interactive harnesses on developer machines, where all skills are distributed and loaded as a plugin.

\subsection{Automated Investigation Pipeline}
\label{sec:design-pipeline}

\begin{figure}[!t]
\centering
\definecolor{psys}{RGB}{30,135,155}%
\resizebox{\columnwidth}{!}{%
\begin{tikzpicture}[
  font=\scriptsize,
  box/.style={draw, rounded corners=2pt, align=center, inner sep=2.2pt, fill=white, minimum height=7mm},
  sys/.style={draw=psys, rounded corners=2pt, align=center, inner sep=2.2pt, fill=psys!10, minimum height=7mm},
  cfg/.style={draw, align=center, inner sep=2.2pt, fill=gray!12, minimum height=7mm},
  arr/.style={-{Stealth[length=1.6mm]}, thick},
  barr/.style={{Stealth[length=1.6mm]}-{Stealth[length=1.6mm]}, thick},
  darr/.style={-{Stealth[length=1.6mm]}, thick, dashed},
  dot/.style={-{Stealth[length=1.6mm]}, thick, dotted},
  inp/.style={draw=blue!55!black, line width=1.1pt, fill=blue!7, rounded corners=2pt, align=center, inner sep=2.2pt, minimum height=7mm},
  outp/.style={draw=green!40!black, line width=1.1pt, fill=green!8, rounded corners=2pt, align=center, inner sep=2.2pt, minimum height=7mm},
  db/.style={cylinder, shape border rotate=90, aspect=0.16, draw, fill=gray!12, align=center, inner sep=2pt, minimum height=11mm, minimum width=22mm}]
  \node[inp, minimum width=20mm] (fire) at (0.95,0) {\textbf{Alert fires}\\(monitoring)};
  \node[box, minimum width=24mm] (el) at (3.75,0) {Event listener: rule\\match, deduplication};
  \node[cfg, minimum width=19mm] (rules) at (6.55,0) {Rules\\(hot-reloaded)};
  \draw[arr] (fire) -- (el); \draw[arr] (rules) -- (el);
  \draw[thick] (el.south) -- (3.75,-0.75);
  \draw[thick] (1.85,-0.75) -- (5.65,-0.75);
  \node[draw=black!60, rounded corners=2pt, fill=gray!8, minimum width=66mm, minimum height=9.5mm] (iap) at (3.75,-1.33) {};
  \node[font=\scriptsize\bfseries, anchor=north, inner sep=1.5pt] at (iap.north) {Internal Agent Platform};
  \node[box, minimum width=60mm, minimum height=4.6mm] (mh) at (3.75,-1.5) {Multiple harnesses};
  \draw[arr] (1.85,-0.75) -- (iap.north -| 1.85,0); \draw[arr] (5.65,-0.75) -- (iap.north -| 5.65,0);
  \node[font=\tiny, fill=white, inner sep=1pt] at (3.75,-0.75) {same skills, several effort levels};
  \node[box, fill=red!5, draw=red!60, minimum width=32mm, minimum height=8.5mm] (cli) at (3.75,-2.45) {Operations and company-wide\\CLIs (behind safeguards)};
  \node[sys, minimum width=12mm, minimum height=8.5mm] (prod) at (0.6,-2.45) {Production\\(read-only)};
  \node[sys, minimum width=12mm, minimum height=8.5mm] (data) at (6.9,-2.45) {Operational\\data};
  \draw[barr] (2.85,-1.805) -- (2.85,-2.02);
  \draw[barr] (4.65,-1.805) -- (4.65,-2.02);
  \node[font=\tiny, text=black!70] at (3.75,-1.915) {query $\leftrightarrow$ results};
  \draw[barr] (cli) -- (prod);
  \draw[barr] (cli) -- (data);
  \node[box, minimum width=34mm] (save) at (3.75,-3.5) {Per-harness record and\\completion event};
  \draw[arr] (cli.south) -- (save.north) node[midway, right, font=\tiny, text=black!70] {save report};
  \node[outp, minimum width=27mm] (ui) at (1.85,-4.6) {\textbf{Alert page}\\result, session, verdict};
  \node[box, minimum width=27mm] (rank) at (5.65,-4.6) {Ranking: best completed\\report per harness family};
  \draw[arr] (rank) -- (ui);
  \node[db] (store) at (9.5,-1.35) {\textbf{Investigation store}\\per-harness records};
  \node[db] (tel) at (9.5,-3.2) {\textbf{Telemetry store}\\launches, failures,\\clicks, verdicts};
  \node[draw, dashed, rounded corners=3pt, gray!70, fit=(store)(tel), inner sep=2.5mm, label={[font=\scriptsize\bfseries, text=black!70]above:Storage}] (stg) {};
  \node[box, minimum width=20mm, text=black!75] (dash) at (9.5,-4.6) {Dashboard,\\reviewed skill changes};
  \draw[arr] (tel.south) -- (dash.north);
  \draw[darr] (save.east) -- (7.75,-3.5) |- (store.west);
  \draw[arr] ([yshift=-2.4mm]store.west) -- (8.05,-1.59) -- (8.05,-4.6) -- (rank.east);
  \node[font=\tiny, text=black!70, align=left, anchor=west] at (7.05,-4.42) {reads};
  \draw[dot] (ui.south) -- ++(0,-0.35) -| (11.0,-3.2) -- (tel.east);
  \draw[dot] (rank.south) -- ++(0,-0.35);
\end{tikzpicture}}
\caption{Automated investigation pipeline, from the firing alert (blue) to the alert page (green). The event listener matches each firing alert against hot-reloaded rules, deduplicates re-firings and storms, and requests the same investigation from the Internal Agent Platform, which runs multiple harnesses in parallel, each at several reasoning-effort levels. Each run queries operational data and production state through the same CLIs engineers use, under the agent identity and safeguards, with read-only access to production, and saves a per-harness record and a completion event to the investigation store, which powers the alert page through a configured ranking. Every step writes to the telemetry store, which feeds the team dashboard and reviewed skill changes.}
\label{fig:pipeline}
\end{figure}
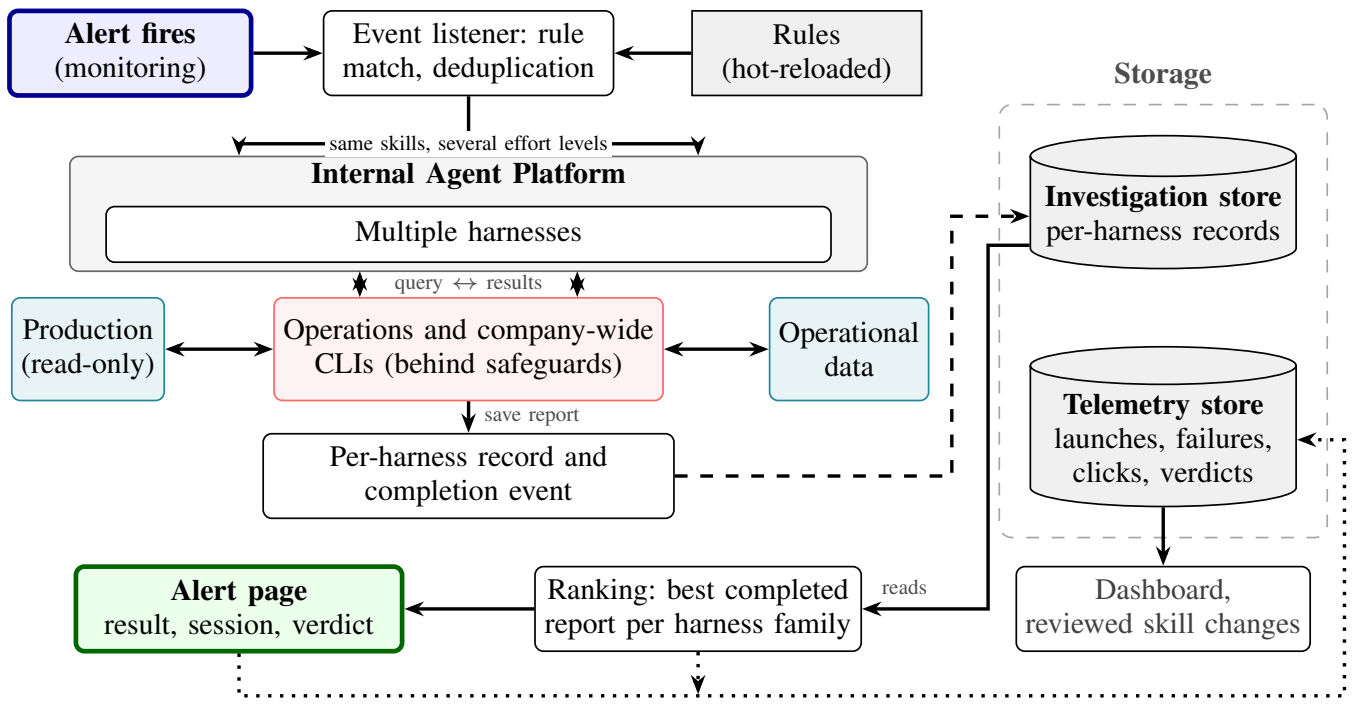

\textbf{Triggering.} An \emph{event listener}, a Rust RPC service, subscribes to alert state changes from the monitoring platform. It evaluates each firing against a hot-reloaded rule set stored in configuration. A rule matches on fields such as urgency threshold and owning on-call rotation. It also carries a prompt template filled from alert fields: the default is ``Investigate \{alert-link\}'' plus instructions for saving the result, and rotations can override it, for example to post low-confidence findings to their own channel.

\textbf{Deduplication and storm control.} Monitoring at WhatsApp scale carries additional challenges: long lasting anomalies may result in alerts re-firing multiple times; and large scale incidents may result in a large volume of similar alert firing at the same time (``storm'')~\cite{zhao2020alertstorm}. We employ deduplication techniques with the listener recording unique alert instance IDs into the persistent data store consulted before each investigation, so re-fired alerts are investigated only once; and storm control techniques with multiple similar alerts being folded into a single aggregated instance.

\textbf{Fan-out to harnesses.} For a matching alert, the listener attaches a runbook pointer and launches parallel investigations on the Internal Agent Platform (Fig.~\ref{fig:pipeline}), which runs multiple harnesses, each at several reasoning-effort levels. The harnesses and their variants are selected through a hot-reloaded configuration list. Adding an experimental variant is a one-line configuration change. Because knowledge is harness-independent, running several harnesses on identical inputs incurs little additional engineering cost. It also provides a continuous, in-production comparison and redundancy when one harness is degraded.

\textbf{Results.} Each harness saves its report through a CLI that writes a per-harness record under the alert instance in the same store, plus a completion event; saved reports remain subject to the access controls and data-handling restrictions that apply to user data. Investigation depth trades off against latency, so each harness family runs at several reasoning-effort levels at once, and the alert page refines its answer as they finish. A configured ranking orders each family's variants by expected quality, and the alert page displays the highest-ranked investigation completed so far. Results are therefore refined progressively: early viewers see a fast initial analysis, which is replaced by a deeper one as it completes. The page presents one analysis per harness family inline and links to the full agent session, from which the engineer can continue the investigation interactively, reuse the result, or submit a verdict annotated with failure categories.

\textbf{Report format.} Reports begin with a two-to-four-sentence summary, followed by root cause with a stated confidence level, impact, and next steps. If the root cause is unknown, the report must say so explicitly and list the hypotheses that were tested. Every cited data point must carry an inline link to the query that produced it (G6).

\subsection{Guardrails as Platform Properties}
\label{sec:design-privacy}

\textbf{Governed Mode.} Automated sessions run in a governed execution environment that provides audited data access, egress controls, and restrictions on public internet access. Before this work, automated agents could not use operational debugging data at scale. We collaborated with the agent platform team and contributed upstream changes to bring governed mode to automated sessions, making \sys{} one of the first systems at Meta capable of investigating alerts using unstructured operational information. For sources designated as requiring governed access, the platform denies standard-environment requests independently of skill instructions. The data-retrieval skill documents the requirement for a governed environment, enabling the agent to explain a denial and direct users to an appropriate workflow.

\textbf{Dedicated agent identity.} Automated investigations do not run under the employee's identity. They use a dedicated identity restricted to the authorized operational sources and alert-triggered workflow. The agent's automated actions are attributed to the agent identity in audit logs rather than to an engineer. Interactive sessions run under the invoking engineer's identity, so the agent does not exceed that engineer's own access.

\textbf{Risk-gated production access.} Agents reach production through WhatsApp's operational tooling: the operational CLI and more than 30 other tools, written and owned by different on-call rotations. None of them originally communicated risk or enforced safety, so we hardened the toolset for agent use with the three mechanisms described below.

\emph{Change risk.} Every command declares a change risk on the five-level scale in Table~\ref{tab:changerisk}. For subcommands of the operations CLI, the change risk is declared alongside the command, so a command that does not classify itself does not compile, and the client reads the risk from that declaration. The one exception is the subcommand that runs arbitrary commands on a remote Erlang node: its declared risk is only a placeholder, so before anything runs, the client sends the complete command to the server, which parses it and returns the risk of the specific remote command. Change risk is orthogonal to data-access requirements: each command also declares whether it requires governed mode, and the platform denies agent requests from outside a governed-mode session.

\begin{table}[!htbp]
\centering
\caption{Change-risk levels and how agent-initiated commands are gated.}
\label{tab:changerisk}
\setlength{\tabcolsep}{3pt}
\begin{tabular}{@{}>{\raggedright\arraybackslash}p{0.27\columnwidth}>{\raggedright\arraybackslash}p{0.33\columnwidth}>{\raggedright\arraybackslash}p{0.34\columnwidth}@{}}
\toprule
\textbf{Change risk} & \textbf{Example} & \textbf{Agent behavior} \\
\midrule
None & Read node state; tail logs & Runs immediately \\
\midrule[0.25pt]
Transient, non-customer-impacting & Suppress an alert; change node weight & Review; requester may self-approve; fails open \\
\midrule[0.25pt]
Persistent, non-customer-impacting & Mark a host bad & Review; self-approval needs a hardware key; fails closed \\
\midrule[0.25pt]
Customer-impacting & Start a database crawler & Peer review; fails closed \\
\midrule[0.25pt]
Agent-restricted & Operations agents must never run & Refused \\
\bottomrule
\end{tabular}
\end{table}

\emph{Agent detection.} Supported tools identify agent callers, including agents in an engineer's interactive session, using credential attributes bound by the platform, with environment and process-ancestry checks as additional signals. This distinguishes an agent acting on behalf of an engineer from the engineer: the gates apply only to agent callers, so human operators and existing scripts are unaffected.

\emph{Human approval.} For an agent caller, any command above the lowest risk opens a review in a human-in-the-loop authorization service: the command blocks, prints a review link, and notifies a reviewer in chat. How the review behaves depends on the risk (Table~\ref{tab:changerisk}). Transient changes may be approved by the requesting engineer and fail open if the service is unavailable (subject to independently enforced data-access safeguards); persistent changes fail closed, and the requester can approve them only with a hardware security key, which an agent cannot use; customer-impacting changes require a peer reviewer and fail closed; and agent-restricted operations are refused outright. Skills instruct the agent to surface the review link, leave the command running, and never claim to approve it.

Change safety logic is defined in a Rust library used by the operational CLI, by standalone Rust tools, by Python tools through native bindings, and by shell scripts, so every tool receives the same gates, telemetry, and audit trail regardless of language. Every invocation is logged with its change risk, arguments, caller, and outcome, and commands above the lowest risk also write an operations-log entry before they execute. Two lower layers back these gates in case a tool is bypassed. At the kernel level, an eBPF-based execution policy on developer servers prevents agent processes from running high-risk binaries, such as those that can mutate production. At the harness level, each harness restricts the agent to a list of permitted commands, so a disallowed command is refused before it reaches any tool. Agent-generated remediation artifacts, such as pull requests, are proposals that go through normal code review.

These guardrails raise the cost of unsafe actions rather than making them impossible. We treat them as layered defenses, not as a proof of safety. Even so, guardrails in the platform are more robust than instructions in a prompt or skill: a prompt can be ignored, misread, or lost when the harness changes, whereas platform controls like identity, execution environment, and command gates provide defenses across harnesses and sessions.

\FloatBarrier

\subsection{Interactive Operations}
\label{sec:design-interactive}

\textbf{CLI.} For day-to-day operations work, engineers run \texttt{waops} CLI, a launcher that installs the latest \sys{} plugin and starts a terminal agent session with it enabled. The same skills run on several interactive CLI harnesses, and the engineer chooses an appropriate harness and execution environment (governed or standard; \S\ref{sec:design-privacy}) for their task. By default, \texttt{waops} CLI selects an appropriate execution environment and models authorized for that environment and the investigation's data scope. Because the plugin is updated at every launch, a skill change reaches every interactive user on their next session.

\textbf{Chat bot.} A web chat entry point opens a governed-mode server-side session, and integrations post into team chat channels. Engineers invoke \sys{} with natural-language requests such as ``investigate \{alert-link\}'', ``debug the deployment blockage for \{service\}'', or ``fetch me the logs of \{node\} in the last hour''.

\textbf{Operational tasks.} Beyond investigation, the domain skills support routine operational tasks from both the CLI and chat, such as unblocking deployments, checking capacity and disaster-recovery status, operating storage clusters, and inspecting individual production nodes. A typical task combines diagnosis with action: the agent gathers evidence with read-only commands, which run directly, and proposes any change that would alter production state. Such a change goes through the gates described above: marking a faulty host bad, for example, blocks until a human reviews it, and because the change is persistent, the requester can approve it only with a hardware security key, which an agent cannot use. In a 30-day window, agent sessions issued about 220,000 operations-CLI commands; 99.7\% were read-only, and commands restricted to humans were blocked.

\subsection{Telemetry, Feedback, and Self-Improvement}
\label{sec:design-improve}

Every launch, start, completion (with latency), failure, suppression, UI render, click, session continuation, and verdict is logged to an event table keyed by alert instance and harness. A plugin hook records interactive usage. A short survey link is included in every report. This data powers a team dashboard and the evaluation below.

Two feedback loops improve the shared skills. Two automated pipelines identify recurring errors in agent sessions and tool-use telemetry and propose reviewed fixes; 204 were proposed and 101 landed. Early experiments reduced some tool-call error classes by up to 90\%. Engineers use verdicts, handoffs, and benchmark findings to encode recurring reasoning failures as workflow guardrails (\S\ref{sec:lessons}, L5). Both loops update the shared skills, so improvements propagate across harnesses.

Investigations also identify opportunities to improve monitoring and services. Of 305 agent self-assessments, 76\% flagged inadequate runbooks and 7\% noisy or mistuned detectors. Repeatedly unopened alerts are additional candidates for review and tuning. Engineers submitted 93 agent-drafted changes, excluding tests; 27 landed, mostly alert changes (6), service fixes (13), and configuration mitigations (5).

\section{Evaluation}
\label{sec:eval}

We answer five research questions:

\begin{itemize}
  \item \textbf{RQ1 (Scale and latency): }How many alerts does \sys{} investigate, and how quickly does it produce a first result?
  \item \textbf{RQ2 (Adoption and engagement):} How widely do engineers use \sys{}, and how often do they use an automated analysis shown on an alert?
  \item \textbf{RQ3 (Benchmarked quality):} How accurate are \sys{} investigations when graded against independently built ground truths?
  \item \textbf{RQ4 (Perceived quality):} Do engineers find the analyses useful, and where do they fall short?
  \item \textbf{RQ5 (Resolution time):} Do alerts on which engineers use \sys{} resolve faster?
\end{itemize}

\textbf{Evaluation window and data.} We evaluate the system using its automated alert investigations. Agent events come from the \sys{} telemetry table, and alert lifecycles from the monitoring platform's table of historic alert instances.

\subsection{RQ1: Scale and Latency}
\label{sec:eval-coverage}

\begin{table}[!htbp]
\centering
\caption{Automated investigation volume and latency (a 30-day window).}
\label{tab:coverage}
\begin{tabular}{@{}lr@{}}
\toprule
Detectors / rotations matched by \sys{} rules & 5,264 / 42 \\
Distinct alert instances investigated & 10,408$^{*}$ \\
\quad per day & $\approx$350 \\
\midrule
Time to first result, p50 / p95 & 5.1 / 11.6 min \\
Alerts with a first result within 10 min & 92\% \\
Orientation time (engineer estimate) & 10--15 min \\
\bottomrule
\multicolumn{2}{@{}p{0.97\columnwidth}@{}}{\footnotesize $^{*}$Re-firings are deduplicated; alerts with a custom automated runbook are excluded.}
\end{tabular}
\end{table}

Table~\ref{tab:coverage} summarizes the pipeline. Investigations start the moment an alert fires. Re-firings of an alert that is already under investigation are deduplicated, and alerts that already have a custom automated analysis, which are rare, are excluded. In the window, \sys{} investigated 10,408 distinct alert instances (9,251 paging, 1,157 lower-urgency), about 350 per day. The first result for an alert arrived after a median of 5.1 minutes, and 92\% of alerts had a result within ten minutes (p95: 11.6 minutes). The analysis is therefore typically ready within the estimated orientation time.

\answerbox{\textbf{Answer to RQ1: }\sys{} investigated about 10,400 alerts in 30 days (about 350 a day), with a median time to first result of 5.1 minutes, shorter than the estimated orientation time.}

\FloatBarrier

\subsection{RQ2: Adoption and Engagement}
\label{sec:eval-adoption}

\begin{table}[!htbp]
\centering
\caption{Usage and engagement (a 30-day window; weekly figures cover its last 7 days). Users active on several surfaces are counted once, so surface shares sum to more than 100\%.}
\label{tab:adoption}
\begin{tabular}{@{}lr@{}}
\toprule
Infrastructure engineers active, weekly & 65\% \\
Infrastructure engineers active, monthly & 85\% \\
Monthly users on the CLI (across harnesses) & 78\% \\
Monthly users on the alert page & 60\% \\
Monthly users on web chat & 3\% \\
Monthly users from outside infrastructure & 50\% \\
Rotations using the alert page & 39 \\
Alerts with the analysis shown & 1,927 \\
Engaged alerts (engagement rate) & 627 (33\%) \\
Engagement interactions & 1,451 \\
\bottomrule
\end{tabular}
\end{table}

\textbf{Adoption.} We count an engineer as active if they invoked a \sys{} skill from the CLI harness or the web chat, launched another harness through the \sys{} launcher, or opened or started an analysis from an alert; users active on several surfaces are counted once (Table~\ref{tab:adoption}). Among WhatsApp infrastructure engineers, 65\% used \sys{} weekly and 85\% monthly; because the denominator includes engineers on leave and in roles that rarely touch production, these shares are lower bounds. About half of the monthly users came from outside WhatsApp infrastructure; we report shares against the infrastructure organization, the population \sys{} was built for, whereas the other measurements in this section include all engineers.

\textbf{Engagement.} We define the \emph{engagement rate} as the share of alerts whose \sys{} panel was rendered on the alert page and on which an engineer then opened the analysis, started an investigation session, copied the result, or opened the full agent session, counted once per alert instance and excluding automated accounts. The panel was rendered on 1,927 alerts, and 627 were engaged (33\%), mostly by opening the analysis (547) or starting an investigation session (150). Engineers opened the pages of only about 19\% of the 10,408 investigated alerts, because most alerts clear before anyone looks and engineers who respond from other tools never see the panel.

\answerbox{\textbf{Answer to RQ2:} 85\% of WhatsApp's infrastructure engineers used \sys{} monthly and 65\% weekly; when engineers opened an alert's page, they used the automated analysis about a third of the time (33\%).}

\FloatBarrier

\subsection{RQ3: Benchmarked Investigation Quality}
\label{sec:eval-benchmark}

To measure correctness, we grade the investigations \sys{} produced in production against independently reconstructed ground truths. We report paging alerts, comparing \sys{} with a general-purpose baseline, the \emph{General Agent}.

\textbf{Configurations.} The production configuration, \emph{\sys{}}, runs on the Internal Agent Platform in governed mode with a frontier model at high reasoning effort. The \emph{General Agent}, a company-wide alert-investigation agent, runs the same frontier model at the same reasoning effort but has no \sys{} skills or environment. A missing or unusable report is left unscored, never counted as zero.

\textbf{Ground truth and unit.} An LLM builder writes the ground truth for each alert from human records only: operational logs and telemetry, on-call logs/chats and shift summaries, incidents, tasks, pull requests, and posts. It runs before any report is read and never sees agent output or the alert's feedback. Each ground truth states the expected cause as claims with evidence and an evidence strength; only causes established with strong or moderate evidence are graded. Ground truths are versioned and can be accepted or corrected by engineers; on-call engineers had reviewed 63, accepting 62 and rejecting one. Repeat firings of an alert form a cluster, and each cluster is graded once through one representative alert, so an alert storm cannot dominate. Alerts whose cause a human stated before the investigations finished are set aside, so that no configuration can copy the answer. Of 7,447 investigated paging alerts, 2,287 had a confident ground truth; they form 1,540 clusters. We use a fixed matched sample of 568 representative alerts from these clusters, each with a report from both \sys{} and the General Agent after these filters.

\textbf{Grading.} Two frontier models from different model families serve as judges~\cite{zheng2023judge} and, with no tools and with agent, product, and model names removed, rate how close each report's root cause is to the ground truth on a single 0--10 scale; a third judge settles material disagreements (11\% of verdicts). A report counts as \emph{exact root cause} when the judges score it 8 or higher, \emph{directionally correct} at 6 or 7, and \emph{misleading} when it commits to a wrong cause; our headline is the share that is exact or directionally correct (6 or higher). Intervals are 95\% bootstraps over alerts, and configurations are compared in pairs on the same alerts.

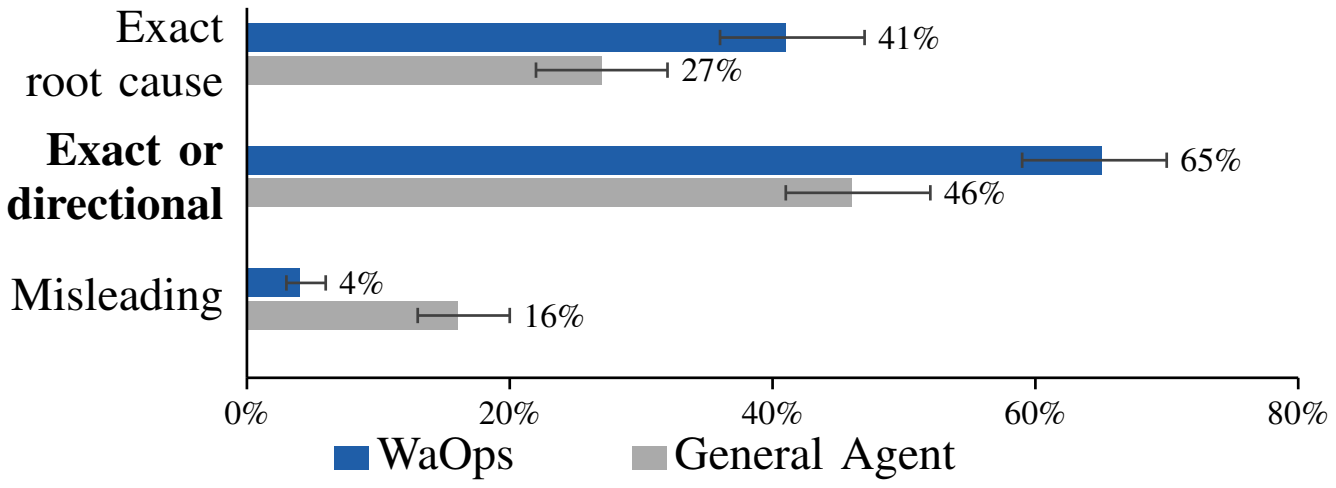
\begin{figure}[!htbp]
\centering
\resizebox{\columnwidth}{!}{%
\begin{tikzpicture}[font=\scriptsize]
\definecolor{cc}{RGB}{31,94,168}\definecolor{ap}{RGB}{110,160,215}\definecolor{ga}{RGB}{170,170,170}
\fill[cc] (1.550,-0.300) rectangle (4.361,-0.450);
\draw[black!75, line width=0.4pt] (4.018,-0.375) -- (4.772,-0.375); \draw[black!75, line width=0.4pt] (4.018,-0.415) -- (4.018,-0.335); \draw[black!75, line width=0.4pt] (4.772,-0.415) -- (4.772,-0.335);
\node[anchor=west, inner sep=1pt, font=\tiny] at (4.802,-0.375) {41\%};
\fill[ga] (1.550,-0.470) rectangle (3.401,-0.620);
\draw[black!75, line width=0.4pt] (3.058,-0.545) -- (3.744,-0.545); \draw[black!75, line width=0.4pt] (3.058,-0.585) -- (3.058,-0.505); \draw[black!75, line width=0.4pt] (3.744,-0.585) -- (3.744,-0.505);
\node[anchor=west, inner sep=1pt, font=\tiny] at (3.774,-0.545) {27\%};
\node[anchor=east, inner sep=1pt, align=right] at (1.470,-0.460) {Exact\\root cause};
\fill[cc] (1.550,-0.940) rectangle (6.006,-1.090);
\draw[black!75, line width=0.4pt] (5.594,-1.015) -- (6.348,-1.015); \draw[black!75, line width=0.4pt] (5.594,-1.055) -- (5.594,-0.975); \draw[black!75, line width=0.4pt] (6.348,-1.055) -- (6.348,-0.975);
\node[anchor=west, inner sep=1pt, font=\tiny] at (6.378,-1.015) {65\%};
\fill[ga] (1.550,-1.110) rectangle (4.703,-1.260);
\draw[black!75, line width=0.4pt] (4.361,-1.185) -- (5.115,-1.185); \draw[black!75, line width=0.4pt] (4.361,-1.225) -- (4.361,-1.145); \draw[black!75, line width=0.4pt] (5.115,-1.225) -- (5.115,-1.145);
\node[anchor=west, inner sep=1pt, font=\tiny] at (5.145,-1.185) {46\%};
\node[anchor=east, inner sep=1pt, font=\scriptsize\bfseries, align=right] at (1.470,-1.100) {Exact or\\directional};
\fill[cc] (1.550,-1.580) rectangle (1.824,-1.730);
\draw[black!75, line width=0.4pt] (1.756,-1.655) -- (1.961,-1.655); \draw[black!75, line width=0.4pt] (1.756,-1.695) -- (1.756,-1.615); \draw[black!75, line width=0.4pt] (1.961,-1.695) -- (1.961,-1.615);
\node[anchor=west, inner sep=1pt, font=\tiny] at (1.991,-1.655) {4\%};
\fill[ga] (1.550,-1.750) rectangle (2.647,-1.900);
\draw[black!75, line width=0.4pt] (2.441,-1.825) -- (2.921,-1.825); \draw[black!75, line width=0.4pt] (2.441,-1.865) -- (2.441,-1.785); \draw[black!75, line width=0.4pt] (2.921,-1.865) -- (2.921,-1.785);
\node[anchor=west, inner sep=1pt, font=\tiny] at (2.951,-1.825) {16\%};
\node[anchor=east, inner sep=1pt, align=right] at (1.470,-1.740) {Misleading};
\draw (1.550,-0.220) -- (1.550,-2.150);
\draw (1.550,-2.150) -- (7.034,-2.150);
\draw (1.550,-2.150) -- (1.550,-2.210) node[below, inner sep=1.5pt, font=\tiny] {0\%};
\draw (2.921,-2.150) -- (2.921,-2.210) node[below, inner sep=1.5pt, font=\tiny] {20\%};
\draw (4.292,-2.150) -- (4.292,-2.210) node[below, inner sep=1.5pt, font=\tiny] {40\%};
\draw (5.663,-2.150) -- (5.663,-2.210) node[below, inner sep=1.5pt, font=\tiny] {60\%};
\draw (7.034,-2.150) -- (7.034,-2.210) node[below, inner sep=1.5pt, font=\tiny] {80\%};
\node[anchor=west, inner sep=0pt] (lg0) at (2.0,-2.570) {\tikz\fill[cc] (0,0) rectangle (0.18,0.12);\,\sys{}};
\node[inner sep=0pt, right=6mm of lg0.east, anchor=west] (lg2) {\tikz\fill[ga] (0,0) rectangle (0.18,0.12);\,General Agent};
\end{tikzpicture}}
\caption{Benchmark results on 568 alerts, one per cluster, graded for both \sys{} and the General Agent, with 95\% intervals: the share of alerts where the report identified the exact root cause, the exact root cause or a directionally correct diagnosis (the headline), or was misleading. Lower is better for misleading.}
\label{fig:bench}
\end{figure}

\textbf{Results.} As Fig.~\ref{fig:bench} shows, \sys{} identified the exact root cause or a directionally correct diagnosis for 65\% of alerts, the exact root cause for 41\%, and was misleading for 4\%. The General Agent reached 46\% for exact root cause or directionally correct, about 19 points lower (95\% CI 13 to 24), 27\% for the exact root cause and was misleading four times as often (16\%); since it differs in skills and environment, the gap reflects the whole setup.

\textbf{Robustness.} The two judges agree closely (ICC 0.92~\cite{shrout1979icc}), and no home-team effect~\cite{panickssery2024self} was detected (0.0 points, $-$0.7 to 0.8). The ranking holds with headline cut-offs of 5 and 7, on human-stated ground truths only, on alerts where no one opened a result, and without the third judge. Because engineers' records are concise, the exact-root-cause share is likely a lower bound.

\answerbox{\textbf{Answer to RQ3:} With independently constructed ground truths and blinded cross-model judging, \sys{} identified the exact root cause for 41\% of alerts and a directionally correct diagnosis for another 24\%, and was misleading for 4\%, outperforming a general-purpose agent.}

\FloatBarrier

\subsection{RQ4: Perceived Quality}
\label{sec:eval-quality}

We draw on three sources of feedback, all self-selected, supplemented by comments from team chats and coordinated dogfooding by infrastructure teams. Feedback was collected through optional in-product channels; participation was voluntary, and responses are reported only in aggregate. \emph{Handoffs.} Two rotations ask, at each shift handoff, how useful \sys{} was during the shift on a 1--5 scale; 10 handoffs averaged 4.4, and 9 rated it 4 or 5. \emph{Verdicts.} Every investigation carries one-click verdicts with tagged failure reasons, which also feed the self-improvement loops (\S\ref{sec:design-improve}). Engineers left 48 verdicts on 44 alerts from 13 rotations. Because 24 of them came from the core \sys{} team, we report the other 24, left by engineers on 10 rotations: 20 of them (83\%) were positive, close to the 85\% across all verdicts. \emph{Survey.} After an interactive session, engineers can rate its usefulness. Of 17 responses, 76\% rated the session ``very useful'' or ``extremely useful,'' 12\% ``moderately useful,'' and 12\% ``not that useful''; none chose ``not at all useful.''

Free-text comments come from verdict details, handoff notes, and a dogfooding round in which engineers from five teams logged assessments of 32 alerts. Positive comments credit correct root causes and fixes, correct localization of the failing component or dependency, and correct conclusions that a spike was transient or harmless; engineers also value the hypothesis as a starting point when it is not fully correct. The most common failure is causal misattribution: blaming a coincident change or dependency. Other recurring themes are shallow investigations that stop at the first plausible signal, missed concurrent operations, gaps in domain knowledge, missing data access, missing or generic mitigations, claims without checkable evidence, and latency. Each theme has led to a skill change, a workflow guardrail (\S\ref{sec:lessons}, L5), a product feature, or a roadmap item.

Self-reported feedback cannot establish whether an analysis was correct; RQ3 measures that against independently built ground truths.

\answerbox{\textbf{Answer to RQ4:} Across three feedback channels, respondents generally rated the analyses as useful: on-call handoffs averaged 4.4 out of 5, 83\% of alert-page verdicts from outside the core team were positive, and 76\% of survey respondents rated sessions ``very useful'' or ``extremely useful.'' Failures cluster around causal attribution, investigation depth, domain knowledge, data access, and latency.}

\subsection{RQ5: Resolution Time}
\label{sec:eval-mttr}

We ask whether alerts on which an on-call engineer used \sys{} resolve faster than alerts on which no engineer did. Time-to-resolve (TTR) is the time from alert fire to alert clear. We approximate clearance using the alert's archival timestamp, which normally follows clearance by about 15 minutes; an alert that re-fires within that interval remains the same instance. We call an alert open until it is archived. This is an observational comparison: engineers choose which alerts to engage with, so none of the results below should be read as causal.

\textbf{Method.} The population is every paging alert instance that \sys{} investigated that fired in a 30-day window and cleared within six days of the window's end (9,655 instances). An instance is \emph{used} if an engineer opened its automated analysis, started an investigation session from it, copied the result, or opened the full agent session (481 instances). A naive comparison is biased because an alert must stay open long enough for an engineer to look at it, and 28\% of used alerts were first used only after they had cleared. Our primary comparison therefore uses a landmark design, a standard survival-analysis technique~\cite{anderson1983landmark}: for each alert first used while still open (348), we measure the time remaining from first use to clear and compare it with the remaining time of not-used alerts still open at the same age, drawing enough age-matched comparisons (100,000 per used alert) that the estimates do not depend on the random seed. Confidence intervals are 95\% bootstrap intervals (4,000 resamples) of the ratio of each statistic, with the matching repeated in each resample. We report the median, the mean, and upper percentiles.

\begin{table}[!htbp]
\centering
\caption{Time remaining after first use for the 348 alerts first used while open, compared with not-used alerts still open at the same age (pool of 9,174 not-used alerts; 100,000 age-matched draws per used alert; a 30-day window). Hours: used / comparison. Faster = 1 $-$ ratio of the statistic; 95\% bootstrap intervals. All comparisons are observational.}
\label{tab:mttr}
\setlength{\tabcolsep}{3pt}
\begin{tabular}{@{}lrr@{}}
\toprule
Statistic & Hours & Faster (95\% CI) \\
\midrule
Median & 1.57 / 2.31 & \textbf{32\% (20--47\%)} \\
Mean & 13.44 / 21.63 & 38\% (16--55\%) \\
p75 & 8.10 / 15.18 & 47\% ($-$9 to 65\%) \\
p90 & 29.39 / 62.10 & 53\% (29--66\%) \\
p95 & 60.52 / 135.92 & 55\% (39--73\%) \\
\bottomrule
\end{tabular}
\end{table}

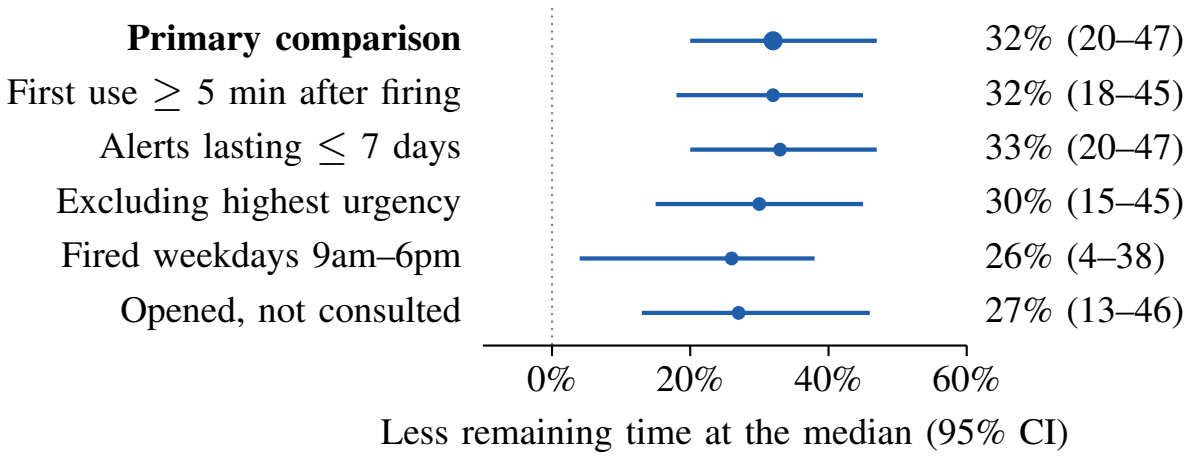
\begin{figure}[!htbp]
\centering
\begin{tikzpicture}[font=\scriptsize]
\definecolor{cons}{RGB}{31,94,168}\definecolor{comp}{RGB}{120,120,120}
\draw[gray, densely dotted] (3.507,-0.104) -- (3.507,-2.336);
\node[anchor=east, inner sep=1pt, font=\scriptsize\bfseries] at (2.950,-0.320) {Primary comparison};
\draw[cons, thick] (4.421,-0.320) -- (5.655,-0.320);
\fill[cons] (4.969,-0.320) circle (1.8pt);
\node[anchor=west, inner sep=1pt] at (6.330,-0.320) {32\% (20--47)};
\node[anchor=east, inner sep=1pt] at (2.950,-0.680) {First use $\geq$ 5 min after firing};
\draw[cons, thick] (4.330,-0.680) -- (5.564,-0.680);
\fill[cons] (4.969,-0.680) circle (1.3pt);
\node[anchor=west, inner sep=1pt] at (6.330,-0.680) {32\% (18--45)};
\node[anchor=east, inner sep=1pt] at (2.950,-1.040) {Alerts lasting $\leq$ 7 days};
\draw[cons, thick] (4.421,-1.040) -- (5.655,-1.040);
\fill[cons] (5.015,-1.040) circle (1.3pt);
\node[anchor=west, inner sep=1pt] at (6.330,-1.040) {33\% (20--47)};
\node[anchor=east, inner sep=1pt] at (2.950,-1.400) {Excluding highest urgency};
\draw[cons, thick] (4.192,-1.400) -- (5.564,-1.400);
\fill[cons] (4.878,-1.400) circle (1.3pt);
\node[anchor=west, inner sep=1pt] at (6.330,-1.400) {30\% (15--45)};
\node[anchor=east, inner sep=1pt] at (2.950,-1.760) {Fired weekdays 9am--6pm};
\draw[cons, thick] (3.690,-1.760) -- (5.244,-1.760);
\fill[cons] (4.695,-1.760) circle (1.3pt);
\node[anchor=west, inner sep=1pt] at (6.330,-1.760) {26\% (4--38)};
\node[anchor=east, inner sep=1pt] at (2.950,-2.120) {Opened, not consulted};
\draw[cons, thick] (4.101,-2.120) -- (5.609,-2.120);
\fill[cons] (4.741,-2.120) circle (1.3pt);
\node[anchor=west, inner sep=1pt] at (6.330,-2.120) {27\% (13--46)};
\draw (3.050,-2.336) -- (6.250,-2.336);
\draw (3.507,-2.336) -- (3.507,-2.406) node[below, inner sep=1.5pt] {0\%};
\draw (4.421,-2.336) -- (4.421,-2.406) node[below, inner sep=1.5pt] {20\%};
\draw (5.336,-2.336) -- (5.336,-2.406) node[below, inner sep=1.5pt] {40\%};
\draw (6.250,-2.336) -- (6.250,-2.406) node[below, inner sep=1.5pt] {60\%};
\node[anchor=north] at (4.650,-2.696) {Less remaining time at the median (95\% CI)};
\end{tikzpicture}
\caption{Reduction in median remaining time after first consultation, with 95\% bootstrap intervals, for the primary landmark comparison (Table~\ref{tab:mttr}) and five sensitivity checks. ``Opened, not consulted'' restricts the comparison group to alerts whose page an engineer opened without consulting the analysis. All comparisons are observational.}
\label{fig:mttr-robust}
\end{figure}

\textbf{Result.} Among alerts first used while open, the alert cleared a median of 1.57 h after first use, compared with 2.31 h for comparable alerts still open at the same age: 32\% less remaining time (95\% CI 20--47\%). The gap widens in the tail: remaining time is 38\% shorter on average and about half as long at the 90th and 95th percentiles (53\% and 55\%), so consulted alerts rarely become the multi-day alerts that dominate the comparison group, although the 75th-percentile interval includes zero. Fig.~\ref{fig:mttr-robust} shows that the median gap holds at 26--33\% across five sensitivity checks, and is smallest for alerts fired during business hours (26\%, 95\% CI 4--38\%). For reference, the naive comparison of total time-to-resolve over all 481 used alerts gives 20\% at the median (95\% CI 10--30\%), with no significant difference at the mean or upper percentiles.

\textbf{Causal interpretation.} We do not claim that \sys{} causes faster resolution. Engineers choose when to consult it, and the alerts and teams that engage differ from those that do not. Attentive rotations, actionable alerts, and business-hours firings could each explain part or all of the gap; the larger gap in the tail is also what selection would produce, because the alerts no engineer acts on include those left firing for days. A causal estimate would need randomized exposure, such as withholding the analysis on a random subset of alerts, which we have not done.

\answerbox{\textbf{Answer to RQ5:} Alerts on which engineers consulted \sys{} while open cleared 32\% sooner (95\% CI 20--47\%) than comparable alerts still open at the same age. This is an association, not evidence that \sys{} causes faster resolution.}

\FloatBarrier

\section{Lessons Learned}
\label{sec:lessons}

These lessons draw on deployment experience and observational data; we did not isolate the effect of individual components or directly measure safety outcomes.

\textbf{L1: Portable operational knowledge outlasted harness changes; only knowledge models cannot infer retained its value.} The most durable artifact of the system is the skill corpus: over the deployment we moved across four harnesses and several model generations, and each move took days of integration work rather than a rewrite. However, this knowledge does not age uniformly. As models improved, much of the general-purpose guidance we had written became redundant: newer agents did it unprompted, and the extra text cost context~\cite{liu2024lost} and occasionally conflicted with the agent's own approach. We have repeatedly pruned skills, shortening descriptions and removing duplicated guidance. What keeps its value is knowledge no model can infer: pointers to the critical operational datasets, undocumented system behavior, naming conventions, recurring failure patterns, and the guardrails in L5. (Deployment experience: \S\ref{sec:context}, \S\ref{sec:design-skills}.)

\textbf{L2: Shared command-line tools served agents and engineers without per-harness integration.} We started with Model Context Protocol (MCP) servers but moved to the tools engineers already use, chiefly command-line interfaces. These work in every harness without per-harness configuration and load no tool schemas into context, a cost others also report~\cite{gan2025ragmcp}. The agent discovers commands through each tool's own help, runs them under the same identity and audit path as a human, and inherits the change-risk gates of \S\ref{sec:design-privacy}, so one set of tools and safeguards serves agents and engineers. (Integration experience: \S\ref{sec:design-privacy}.)

\textbf{L3: Proactive investigation is adopted where on-demand investigation was not.} In an early version, an investigation had to be requested with a button, ran under the requesting engineer's credentials, and took minutes, so it rarely completed before the engineer's own investigation had progressed. Triggering the investigation at alert time reverses this ordering: the analysis is ready in about five minutes, within the estimated orientation time, and running a fast and a deep investigation side by side (high and extra-high reasoning effort) serves both the engineer who looks immediately and the one who looks later. Result availability is an adoption requirement alongside accuracy. Proactivity has a cost: about 350 alerts are investigated a day, although engineers open only about one in five investigated alerts (\S\ref{sec:eval-adoption}). We accept this cost so that the analysis is ready before any engineer opens the alert, but triggering more selectively, such as skipping alerts that routinely clear on their own, is a direction for future work. (Deployment experience; evaluation: RQ1, RQ2.)

\textbf{L4: Governed execution and identity are platform properties.} The principal obstacle was not model capability but access: automated agents could not use operational debugging data at scale until an audited environment supported unattended sessions under a non-human identity. We addressed it at the platform layer, through governed mode and an agent identity, and not in skills. Interactive sessions can use a governed or standard environment, allowing engineers to select the least-privileged option that meets their debugging needs. (Deployment constraints: \S\ref{sec:context}, \S\ref{sec:design-privacy}.)

\textbf{L5: Encoding recurring failure modes as guardrails improved quality between model upgrades.} Many investigation failures were not one-off mistakes. They were recurring reasoning errors, and we encoded each as an explicit rule in the workflow: (a) \emph{Temporal precedence overrides semantic plausibility}: a change that deployed after the anomaly began cannot be its cause, however relevant its code looks. (b) \emph{Falsify before naming}: the workflow requires confirmation that a candidate change deployed to the affected scope and that the symptom was absent beforehand. (c) \emph{``Transient'' is a description, not a root cause.} (d) \emph{No negative claims from unchecked commands}: the workflow permits a claim of ``no related incidents'' only after a successful search. (e) \emph{Resolved alerts deserve full rigor}: investigations of resolved alerts examine the firing window rather than the current state. (f) \emph{Break aggregates down first}: the workflow requires decomposition of aggregates before interpreting max or percentile series labels. (g) \emph{Depth over speed}: the workflow favors explicit uncertainty and further investigation over a premature all-clear. These rules map directly to the negative feedback categories in RQ4. This pattern of observing a failure, naming it, and encoding it as a gate is our main mechanism for improving quality between model upgrades. Some of these rules encode general reasoning discipline that stronger models may follow unprompted; like other general guidance (L1), we expect to retire them, using the benchmark to check that removing a rule does not lower accuracy. The automated loop described in \S\ref{sec:design-improve} applies the same pattern to tool-use errors at scale. (Feedback: RQ4; improvement loops: \S\ref{sec:design-improve}.)

\textbf{L6: Verifiable claims support calibrated trust and suppress unsupported conclusions.} Requiring an inline link for every cited data point serves two purposes. It lets an engineer audit a claim in one click, which builds calibrated trust. It also acts as a self-check: claims that the agent cannot support with a query it executed tend to disappear from the report. (Report-design experience: \S\ref{sec:design-pipeline}.)

\textbf{L7: Explicit feedback was scarce; quality signals must come from behavior and graded samples.} Survey responses and one-click verdicts stayed rare relative to usage, and both are self-selected. Useful quality signals therefore have to come from behavior (continue-session, copy, re-investigation), from comparing against what the human ultimately did (the culprit change, the incident root cause), and from graded samples. (Feedback: RQ4.)

\textbf{L8: Agent safeguards also protect human operators.} Risk-classifying operational commands and routing mutations through human approval was motivated by agents, but it also protects human operators. Defaulting to a closed policy (operations stay off until individually vetted and allow-listed) allowed agent capabilities to expand incrementally without incidents. Because the gates live in a shared library and a reusable review client rather than in \sys{}, teams outside WhatsApp have since adopted them for their own operational CLIs. (Tooling-adoption experience: \S\ref{sec:design-privacy}.)

\section{Threats to Validity}
\label{sec:threats}

\textbf{Construct validity.} Alert clear time, which we approximate with the archival timestamp, is an imperfect proxy for resolution effort (\S\ref{sec:eval-mttr}): many alerts clear when a metric recovers or a detector's clear window elapses, independently of what the on-call engineer did. ``Engagement'' captures interactions on the alert page, but not engineers who read a result elsewhere or used the interactive surfaces. Engineer feedback is self-reported. The benchmark's ground truths are written by an LLM, and human checks are small (63 reviewed); 41\% of the graded alerts have no human-stated cause, and on-call sources may quote agent output. Results come from a filtered set (568 of 2,287 alerts with a confident ground truth), and longer reports tend to score higher.

\textbf{Internal validity.} Engagement is not randomly assigned, so the resolution-time comparison is observational (\S\ref{sec:eval-mttr}). We did not run a randomized holdout, because withholding analyses from paging alerts was judged unacceptable for on-call engineers. Stronger designs are difference-in-differences across staggered rotation onboarding~\cite{angrist2009mostly} and intent-to-treat on investigations that failed for infrastructure reasons; both rely on parallel-trends and exogeneity assumptions that would need to be tested.

\textbf{External validity.} \sys{} serves one organization with a particular stack (Erlang services, Meta's monitoring and deployment tooling). Its benefits depend on agent-accessible tooling (a unified CLI) and on alert documentation quality, which vary across organizations. We expect the lessons (L1--L8) to transfer more readily than the specific numbers.

\textbf{Reliability.} Some operational data sources have short retention, which limits retrospective re-analysis and backtesting, so we report a recent 30-day window rather than the whole deployment. Later changes (for example, harness migrations) will move the numbers.

\section{Related Work}
\label{sec:related}

\textbf{AIOps and incident management.} Surveys and empirical studies characterize failure management in large online services~\cite{dang2019aiops,notaro2021survey} and how incidents are triaged and mitigated in practice~\cite{chen2019incident,ghosh2022fight,beyer2016sre}.

\textbf{LLMs for root cause analysis.} Ahmed et al.~\cite{ahmed2023recommending} showed that fine-tuned LLMs can recommend root causes and mitigations for cloud incidents. RCACopilot~\cite{chen2024rcacopilot} combines predefined handlers that collect diagnostics with LLM-based category prediction. In-context learning with retrieved incidents improves RCA without fine-tuning~\cite{zhang2024automated}, and LLMs summarize outages for engineers~\cite{jin2023assess}. Goel et al. incorporate knowledge from across the incident lifecycle~\cite{goel2024xlifecycle}. Unlike these systems, which focus on prediction quality for a single pipeline, \sys{} reports end-to-end production deployment, delivery, and measurement across interchangeable harnesses.

\textbf{Agents with tools.} ReAct-style agents~\cite{yao2023react} underpin RCAgent~\cite{wang2024rcagent}, which runs autonomous tool-augmented agents in a cloud setting, and Roy et al.~\cite{roy2024exploring}, who evaluate ReAct agents for cloud RCA and report that agents are competitive but limited by tool access and knowledge. D-Bot~\cite{zhou2024dbot} applies LLM agents to database diagnosis. Benchmarks such as OpenRCA~\cite{xu2025openrca}, AIOpsLab~\cite{chen2025aiopslab}, and ITBench~\cite{jha2025itbench} evaluate agents on RCA and broader IT-operations tasks, similar to SWE-bench for code~\cite{jimenez2024swebench}. Our experience complements these: in production, knowledge encoding, controlled operational access, delivery timing, and measurement mattered at least as much as reasoning ability. Our skills package operational knowledge separately from tool access.

\textbf{Survey of existing systems.} We surveyed internal Meta systems, commercial AI SRE products, open-source agents, and the research systems above. At Meta, codified analyzers have long run team-written diagnostic code when an alert fires, and several teams run investigation agents of their own, typically on a single harness. Commercial AI SRE systems investigate alerts or incidents as they unfold, and some open-source SRE agents offer a background operator mode. Each of these runs its knowledge inside a single runtime, and their public results are largely vendor-reported. We found none that combines what \sys{} does: the same version-controlled skills, run unchanged on several harnesses, both on every paging alert and in engineers' own terminals; platform-enforced operational-access and production-change controls, including tool-level change-risk gating; and a production evaluation against ground truth.

\section{Conclusion}
\label{sec:conclusion}

Operations agents have been harder to deploy than coding agents because they act on live production systems and lack readily available ground truth. \sys{} shows that this deployment gap (\S\ref{sec:intro}) can be closed at the scale of a large messaging service. It investigates alerts as they fire and places an analysis on the alert page within minutes, keeps operational knowledge in version-controlled skills that run unchanged across harnesses, relies on the platform to enforce operational-access and production-change controls, and turns engineer feedback and recurring failures into reviewed skill changes; it has become part of routine operations for most infrastructure engineers. Graded against independently built ground truths, it identified the exact root cause or a directionally correct diagnosis for 65\% of alerts and was misleading for 4\%; alerts on which engineers consulted it cleared 32\% sooner at the median, an association rather than a causal estimate. The lessons (\S\ref{sec:lessons}) suggest what operations agents need beyond a capable model: operational knowledge that models cannot infer, kept portable across harnesses; command-line tools shared with engineers; investigations that start before anyone asks; governed execution and identity enforced by the platform; recurring reasoning failures encoded as guardrails; claims that can be verified; quality signals drawn from behavior and graded samples rather than explicit feedback; and safeguards that protect human operators as well. Next steps include extending automated investigation and its evaluation to incidents, selective triggering and alert cleanup informed by which alerts engineers act on, persistent memory across investigations, broader graded-accuracy benchmarks, quasi-experimental impact estimates, and human-on-the-loop remediation.

\section*{Acknowledgment}

We thank the engineers who contributed skills, reviewed ground truths, and dogfooded \sys{}; the platform and infrastructure teams who supported the deployment; and WhatsApp software engineering and production engineering leadership for their support. Generative AI tools (Claude and GPT) assisted with writing, figures, and data analysis; the authors reviewed all such content.

\end{document}